\documentclass[10pt,twocolumn,letterpaper]{article}
\usepackage[pagenumbers]{cvpr}
\definecolor{cvprblue}{rgb}{0.21,0.49,0.74}
\usepackage[breaklinks,colorlinks,allcolors=cvprblue]{hyperref}
\hypersetup{pdftitle={Factorized Fast Memories for Linearizing Vision Transformers},
pdfauthor={Yuxin Mao, Yuting He, Zhen Qin, Jinxing Zhou, Yuchao Dai, Yonghong Tian}}
\usepackage{csquotes}
\usepackage{threeparttable}
\usepackage{booktabs,tabularx}

\usepackage{multirow}
\usepackage{colortbl}   %
\usepackage{pifont}
\newcommand{\cmark}{\ding{51}}
\newcommand{\xmark}{\textcolor{black!35}{\ding{55}}}
\definecolor{ours}{gray}{0.92}
\newcommand{\dneg}[1]{\textsubscript{\,\textcolor{red!70!black}{$-$#1}}}

\newcommand{\dnoise}[1]{\textsubscript{\,\textcolor{black!45}{#1}}}

\title{Factorized Fast Memories for Linearizing Vision Transformers}
\author{
Yuxin Mao$^{1}$ \quad Yuting He$^{2}$ \quad Zhen Qin$^{3}$ \quad Jinxing Zhou$^{4}$ \quad Yuchao Dai$^{2}$ \quad Yonghong Tian$^{1}$\\[4pt]
{\normalsize $^{1}$Guangdong Provincial Key Laboratory of AI for Science, Shenzhen Graduate School, Peking University}\\
{\normalsize $^{2}$Northwest Polytechnical University}\\
{\normalsize $^{3}$TapTap \qquad $^{4}$Hefei University of Technology}
}
\begin{document}
\maketitle
\begin{abstract}
Linearizing pretrained Vision Transformers into test-time training (TTT) layers replaces softmax attention with fast memories updated on the current image.
A single fast memory superimposes the associations of all patches, so queries from different regions retrieve similar responses, while replicating complete fast learners repeats feature adaptation for every copy.
Since the adapted feature map describes the whole image, we propose Factorized Fast Memories (FFM), which factorize a fast learner into one image-adaptive feature map shared within each head and multiple bank-specific associative states.
Each additional bank adds only an associative matrix and reuses query features computed once.
Learned write assignments distribute patches across banks and summarize each bank's keys into an image-dependent address, through which each query reads a content-based mixture of banks.
The same assignments define bank-level relational distillation, which aggregates teacher attention into query-to-bank targets that supervise these reads.
Memory computation remains linear in token count for a fixed bank count and feature dimension.
By linearizing pretrained Transformers, FFM achieves 72.19/79.41/81.32\% top-1 accuracy on DeiT-T/S/B, reduces DiT-XL/2 FID from 3.21 to 2.40, and reaches 0.74 on GenEval benchmark.
\end{abstract}

\section{Introduction}
\label{sec:intro}

\begin{figure}[t]
    \centering
    \includegraphics[width=1.0\linewidth]{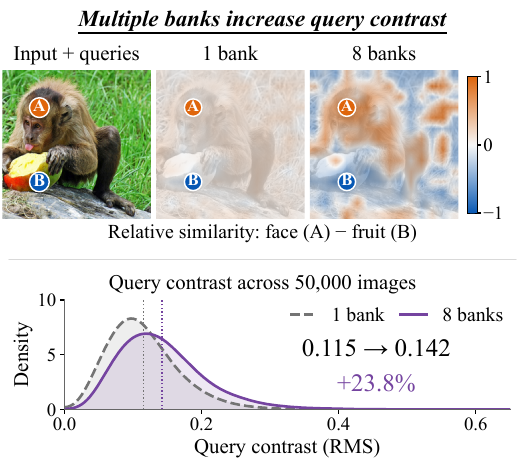}
    \vspace{-6mm}
\caption{\textbf{A single fast memory blurs query-specific retrieval.}
Top: difference between the cosine-similarity maps of a face query (A)
and a fruit query (B) in a linearized DeiT~\cite{touvron2021deit}, shown on a shared color scale.
With one bank, the two queries retrieve nearly identical responses;
with eight banks, they separate.
Bottom: distribution of query contrast (RMS of the difference
map). Eight banks raise the mean contrast.}
    \label{fig:teaser}
    \vspace{-4mm}
\end{figure}

\begin{figure*}[t]
    \centering
    \includegraphics[width=0.95\linewidth]{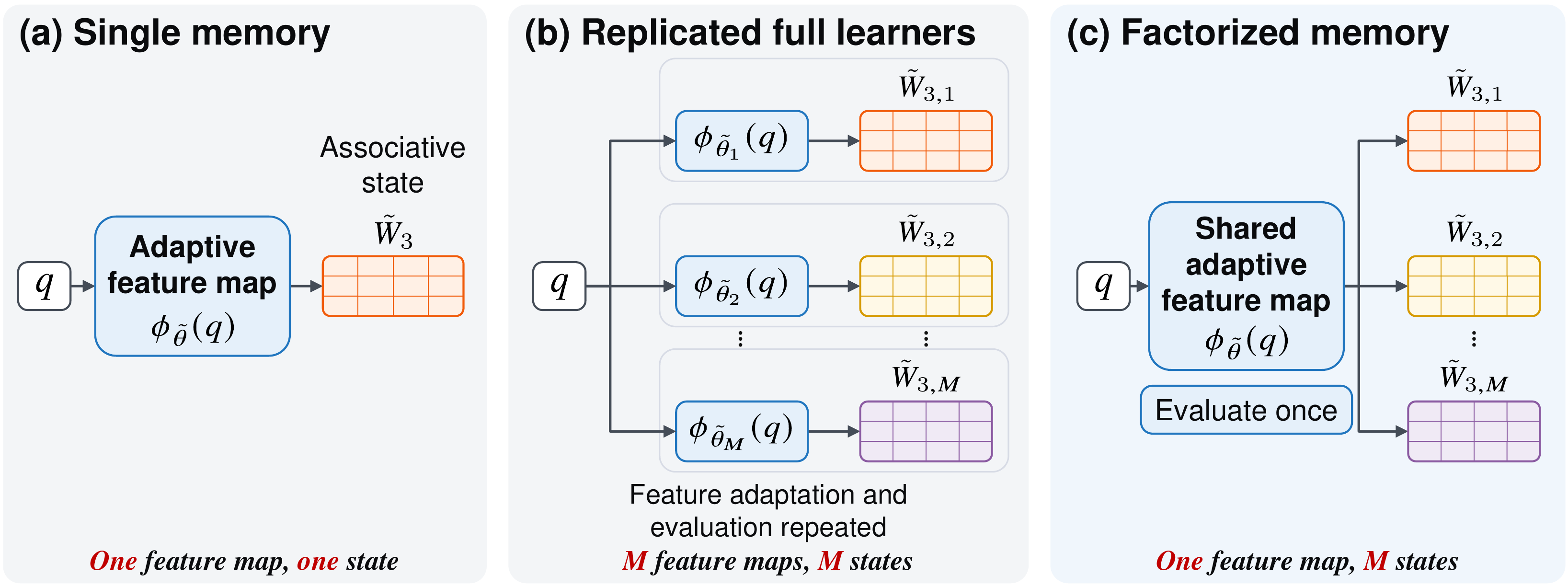}
    \vspace{-2mm}
    \caption{\textbf{Shared feature adaptation, expanded associative memory.}
    Tildes denote fast weights updated on the current image.
    (a) A single memory applies one adaptive feature map
    $\phi_{\tilde\theta}$ and one associative state $\tilde W_3$.
    (b) Replicated full learners duplicate both components, so feature
    adaptation and query feature evaluation are repeated $M$ times.
    (c) Factorized memory shares one feature map, evaluated once per query,
    across $M$ associative states $\tilde W_{3,1},\dots,\tilde W_{3,M}$.}
    \label{fig:arch_compare}
    \vspace{-4mm}
\end{figure*}

Vision Transformers aggregate visual context through global
self-attention~\cite{dosovitskiy2021vit,touvron2021deit,mao2026learning}, whose
quadratic cost limits scalability to dense visual inputs.
Linear attention~\cite{katharopoulos2020transformers,choromanski2021performer,ba2016fastweights,schlag2021linear,qin2026lightnet,li2025minimax,chen2025minimax} reduces this cost by encoding key-value associations
in compact fast-weight states and retrieving them through
queries.
Test-time training (TTT)~\cite{sun2023learning,sun2024ttt} generalizes these states to nonlinear fast learners that are updated on the current
input, providing a flexible basis for efficient visual modeling~\cite{han2026vit3}.
Linearizing pretrained Transformers~\cite{zhang2025lolcats,wang2025lit,liu2024clear} brings these operators to existing models while reusing their learned representations, and $T^{5}$~\cite{li2026linearizing} realizes this conversion for TTT through architectural and representational alignment.

A fast memory must hold the associations of an image in one
compact state.
Softmax attention lets each query select the associations relevant to
it, whereas a single fast memory superimposes the associations of all
patches, so queries from different regions tend to retrieve similar
responses.
Figure~\ref{fig:teaser} (top) shows this effect in a linearized DeiT~\cite{touvron2021deit}: with a
single memory, responses to a face query and a fruit query are
nearly indistinguishable across the image.
A TTT fast learner reads a query as
$\phi_{\tilde\theta}(q)\,\tilde W_3$, combining a feature map
$\phi_{\tilde\theta}$ adapted to the image with an associative
state $\tilde W_3$ that maps features to values
(Figure~\ref{fig:arch_compare}~(a)).
The way to add capacity is to replicate complete learners,
$\phi_{\tilde\theta_m}(q)\,\tilde W_{3,m}$ for $m=1,\dots,M$
(Figure~\ref{fig:arch_compare}~(b)).
This scales both components together, so every added state
repeats feature adaptation and query feature evaluation.
Yet the two components play different roles: the feature map describes
the image as a whole, while the associations vary across
regions.
This raises the question:
\emph{which part of a fast memory needs to scale with the diversity
of visual associations?}

We answer this question with \textbf{Factorized Fast Memories (FFM)}, which keep one image-adaptive feature map per head and expand only the associative states, giving bank-specific reads $\tilde W_{3,m}\,\phi_{\tilde\theta}(q)$
(Figure~\ref{fig:arch_compare}~(c)).
The feature map is updated once using all patches, while each associative state is updated with its bank's normalized write assignments.
The banks therefore share one adapted feature space but store different combinations of feature--value associations.
Each additional bank adds only an associative matrix, the query features $\phi_{\tilde\theta}(q)$ are evaluated once and reused by all banks, and memory computation remains linear in token count for a fixed bank count and feature dimension.
With eight banks, queries from different regions retrieve clearly separated responses (Figure~\ref{fig:teaser} (bottom)).

Multiple banks raise a further question: \emph{how should each query decide which banks to read?}
We propose the same write assignments that build the memory.
The keys assigned to each bank are summarized into an image-dependent address, and each query reads a content-based mixture of the $M$ bank outputs through these addresses.
Prediction-level distillation~\cite{hinton2015distilling} supervises only the final output and leaves this read distribution unspecified.
Token-level attention matching~\cite{zhang2024hedgehog} is also a poor fit, because the student never forms an explicit token-to-token attention map.
Following relational distillation~\cite{park2019relational,tung2019similarity,wang2020minilm}, we instead aggregate teacher attention through the student's write assignments, producing query-to-bank targets that express the teacher's attention mass in the student's bank coordinates.
One set of assignments thus determines how the memory is written, how it is addressed, and how its retrieval is supervised.
Linearizing pretrained DeiT-T/S/B with FFM achieves 72.19/79.41/81.32\% top-1 accuracy on ImageNet-1K, outperforming single-memory variants by 0.94/0.31/0.16 points, respectively. The same approach improves DiT-XL/2 FID from 3.21 to 2.40 over $T^5$ and achieves 0.74 GenEval and 84.61 DPG-Bench on SD3.5 Medium. Ablation studies further validate the effectiveness of feature sharing, multi-bank associations, and content-based memory access.
Our contributions are as follows:
\begin{itemize}
\item We propose Factorized Fast Memories for linearizing pretrained
Vision Transformers, decoupling shared image-adaptive feature
learning from bank-specific associative storage to scale memory
capacity efficiently.
\item We unify memory writing, addressing, and retrieval
supervision through write assignments, using content-based
bank retrieval and bank-level relational distillation.

\item We demonstrate that factorized memories produce more
query-distinct responses and improve conversion performance
on image classification and generation tasks.
\end{itemize}

\section{Related Work}
\label{sec:related_work}

\noindent\textbf{Efficient Attention and Fast Weight Models.}
Efficient attention reduces the cost of token interactions through
kernel formulations and low-rank
approximations~\cite{katharopoulos2020transformers,choromanski2021performer,wang2020linformer,xiong2021nystromformer}.
In vision, Swin restricts attention to shifted local
windows~\cite{liu2021swin}, while EfficientViT combines linear attention
with multi-scale processing~\cite{cai2023efficientvit}.
A complementary line represents context through fast
weights~\cite{ba2016fastweights,schlag2021linear}.
TTT extends this view to learnable memory models updated on the
sequence~\cite{sun2024ttt}.
LaCT uses large-chunk updates to scale nonlinear
memory~\cite{zhang2026lact}, and ViT$^3$ studies inner-model architectures
and update procedures for vision~\cite{han2026vit3}.
We study how to organize the adapted state within an attention head.

\begin{figure*}[t]
\centering
\includegraphics[width=\linewidth]{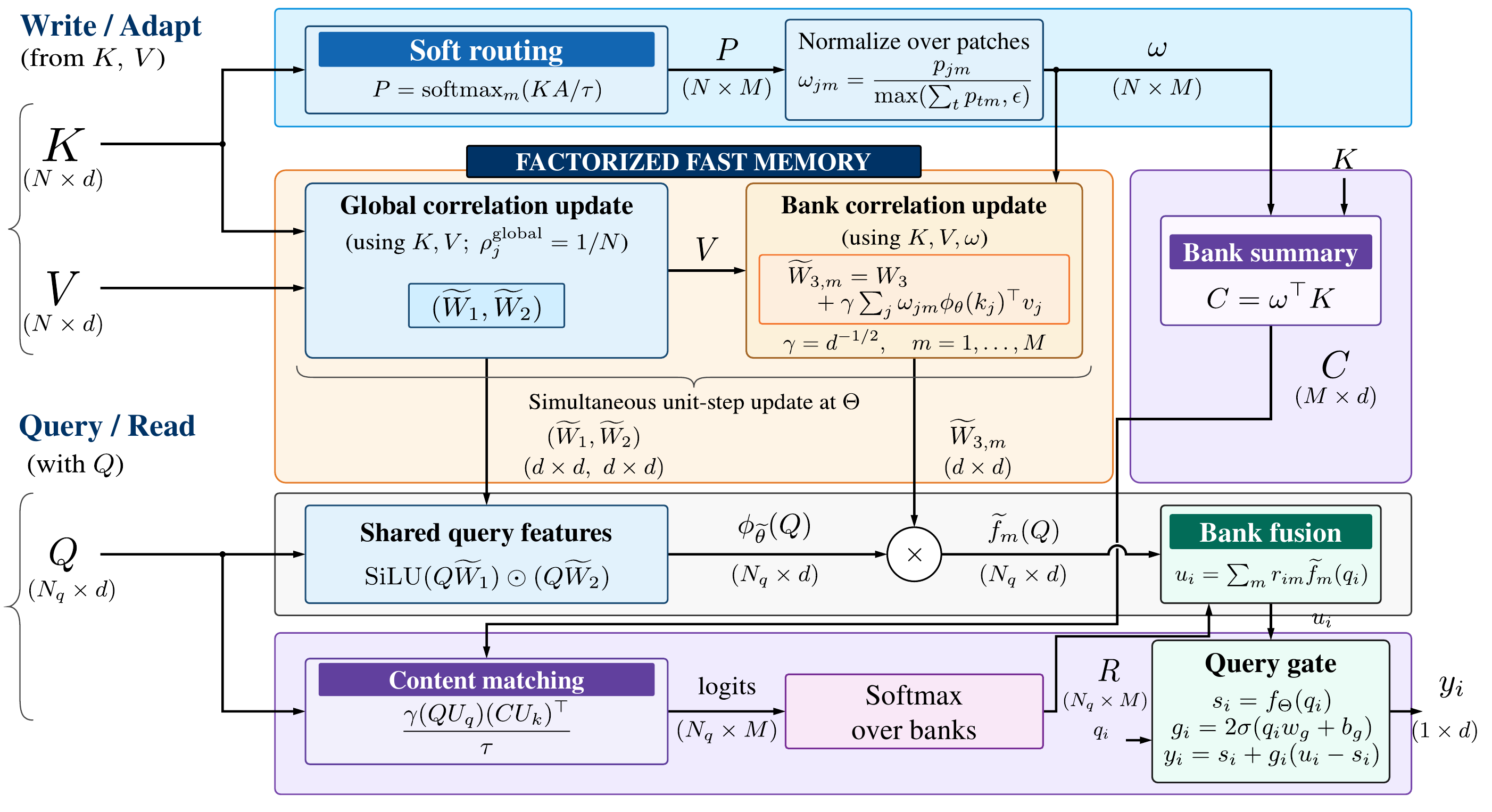}
\vspace{-4mm}
\caption{\textbf{Overview of Factorized Fast Memories.} Keys and values construct a shared adaptive feature map and bank-specific associative states. Queries retrieve and fuse bank responses through content-dependent routing, followed by a query-dependent output gate.}
\label{fig:main_figure}
\vspace{-4mm}
\end{figure*}

\noindent\textbf{Linearizing pretrained Transformers.}
Conversion seeks to retain pretrained representations while
replacing costly contextual operators.
LoLCATs combines attention transfer with low-rank
adaptation~\cite{hu2022lora} to linearize language
models~\cite{zhang2025lolcats}.
For diffusion Transformers, LiT investigates weight inheritance and
hybrid distillation~\cite{wang2025lit}, while CLEAR uses local attention
windows to obtain linear-complexity interactions~\cite{liu2024clear}.
Transformer-to-TTT aligns softmax attention and TTT through
choices including key normalization and local spatial
mixing~\cite{li2026linearizing}.
We adopt this conversion framework to allocate fast-memory
capacity between nonlinear feature adaptation and associative storage.

\noindent\textbf{Memory organization and retrieval.}
Routing and sharing provide ways to organize bounded memory.
MoM routes tokens among memory states and includes a shared
memory for global sequence information~\cite{du2026mom}.
Universal TTT shares fast-weight states across depth, with
dense and routed-expert instantiations~\cite{cai2026universal}.
Agent Attention mediates global interactions through a small set of
agent tokens~\cite{han2024agent}.
Double-Take studies memory capacity and cross-position binding through
multi-step updates and mixing mechanisms~\cite{raghavan2026doubletake}.
Our design separates adaptation scopes within each layer and head:
banks share an updated nonlinear feature map while retaining distinct
associative matrices.
Learned read addresses summarize the keys assigned during writing, coupling
retrieval to the image-specific organization of states.

\noindent\textbf{Relational Distillation and Supervision.}
Knowledge distillation transfers teacher predictions and intermediate
representations~\cite{hinton2015distilling,romero2015fitnets,zagoruyko2017attention}.
Relational approaches preserve dependencies among examples or
tokens~\cite{park2019relational,tung2019similarity,wang2020minilm}.
TTCD uses discrepancies between long-window teachers and short-window
students as an inner-loop objective for fast-weight
updates~\cite{wang2026ttcd}.
Our read-distillation loss provides outer-loop supervision for memory
access by explicitly guiding which banks each query selects.
Teacher token attention is aggregated through detached student write
assignments to form query-to-bank targets, aligning relational
supervision with the student's associative organization.

\section{Method}
\label{sec:method}
\noindent\textbf{Overview.}
We propose Factorized Fast Memories to linearize pretrained
Vision Transformers (Figure~\ref{fig:main_figure}).
Our approach decouples shared feature adaptation from
bank-specific associative storage through three components:
\textbf{(i)} Factorized Visual Fast Memory
(Sec.~\ref{sec:memory_factorization}) shares an adaptive
feature map across associative states.
\textbf{(ii)} Content-Dependent Writing and Retrieval
(Sec.~\ref{sec:memory_access}) uses patch assignments for
memory writing and content-addressed retrieval.
\textbf{(iii)} Teacher-Guided Memory Learning
(Sec.~\ref{sec:integration_training}) combines prediction
distillation with bank-level retrieval supervision.
Hardware-efficient implementation
(Sec.~\ref{sec:hardware_efficient}) further reduces
computation and memory overhead.

\subsection{Factorized Visual Fast Memory}
\label{sec:memory_factorization}

A nonlinear fast-weight memory combines a feature transformation
with a mapping from features to values. Maintaining multiple
complete learners replicates both components. To avoid this
redundancy, we share the adapted feature transformation across
$M$ banks while assigning each bank a separate associative matrix.

For a single attention head of dimension $d$, let
$K,V\in\mathbb{R}^{N\times d}$ contain the keys and values
of $N$ image patches, and let $Q\in\mathbb{R}^{N_q\times d}$
contain $N_q$ queries, including a classification query when present.
All token vectors are row vectors. For an input $x$, we define:
\begin{equation}
    \begin{aligned}
    \phi_{\theta}(x)
        &=\operatorname{SiLU}(xW_1)\odot(xW_2),\\
    \widetilde f_m(x)
        &=\phi_{\widetilde\theta}(x)\widetilde W_{3,m},
    \end{aligned}
    \label{eq:factorized_memory}
\end{equation}
where $\operatorname{SiLU}$ is the sigmoid linear unit activation
and $\odot$ denotes elementwise multiplication.
The feature parameters $\theta=\{W_1,W_2\}$ and associative
matrix $W_3$ form the slow parameters $\Theta=\{\theta,W_3\}$,
with $W_1,W_2,W_3\in\mathbb{R}^{d\times d}$.
The corresponding slow memory is $f_{\Theta}(x)=\phi_{\theta}(x)W_3$.
A tilde denotes parameters adapted to the current image.
The slow parameters are learned across images, while the fast
states are constructed anew during both training and inference.

This factorization assigns different adaptation scopes to the
two components.
The shared $\widetilde\theta$ defines an image-adaptive feature
space, whereas $\widetilde W_{3,m}$ stores bank-specific
feature--value associations.
All banks start from the same slow parameters and specialize
through their associative updates.
Each layer and head maintains its own memory.
The fast state contains $(M+2)d^2$ entries per head, compared
with $3Md^2$ for $M$ complete learners of the same width.
Additional banks therefore expand associative storage while
reusing the shared feature adaptation.

\subsection{Content-Dependent Writing and Retrieval}
\label{sec:memory_access}

\noindent\textbf{Prototype-guided writing.}
A learned prototype matrix
$A=[a_1,\ldots,a_M]\in\mathbb{R}^{d\times M}$
defines patch-to-bank assignments:
\begin{equation}
    \begin{aligned}
    p_{jm}&=\left[\operatorname{softmax}(k_jA/\tau)\right]_m,\\
    \omega_{jm}&=\frac{p_{jm}}
        {\max\!\left(\sum_{t=1}^{N}p_{tm},\epsilon\right)},
    \end{aligned}
    \label{eq:write_assignment}
\end{equation}
where the temperature $\tau$ controls assignment sharpness, and
$\epsilon$ ensures numerical stability.
The probabilities $p_{jm}$ distribute each patch across banks,
while $\omega_{jm}$ normalizes patch contributions within a bank.
The latter prevents the associative update magnitude from
scaling with the bank's assignment mass, except when
the numerical floor is active.

Given these assignments, we construct fast states using
a weighted correlation objective:
\begin{equation}
    \mathcal{L}_{\mathrm{assoc}}(\Theta;\rho)
    =-\gamma\sum_{j=1}^{N}\rho_j
    \left\langle\phi_{\theta}(k_j)W_3,v_j\right\rangle,
    \label{eq:association_objective}
\end{equation}
where $\gamma=d^{-1/2}$, the feature matrices use uniform
image-wide weights $\rho_j^{\mathrm{global}}=1/N$,
whereas each associative matrix uses bank weights
$\omega_{:m}$.
A single unit-step update gives:
\begin{equation}
    \begin{aligned}
    \widetilde W_r
        &=W_r-\nabla_{W_r}
        \mathcal{L}_{\mathrm{assoc}}
        (\Theta;\rho^{\mathrm{global}}), r\in\{1,2\},\\
    \widetilde W_{3,m}
        &=W_3+\gamma\sum_{j=1}^{N}
        \omega_{jm}\phi_{\theta}(k_j)^\top v_j,
    \end{aligned}
    \label{eq:fast_updates}
\end{equation}
where the associative matrix update is the closed-form gradient
step of $\mathcal{L}_{\mathrm{assoc}}(\Theta;\omega_{:m})$
with respect to $W_3$.
All updates are evaluated at the same slow parameters $\Theta$,
forming one simultaneous adaptation step.
Writing therefore uses slow key features $\phi_\theta(K)$,
while retrieval uses adapted query features
$\phi_{\widetilde\theta}(Q)$.
The updates are computed analytically and differentiated through
during outer-loop training.

\noindent\textbf{Content-addressed retrieval.}
To retrieve the stored associations, we construct an
image-dependent content address for each bank by aggregating
its assigned keys. Queries then select banks based on
these addresses:
\begin{equation}
    \begin{aligned}
    c_m
        &=\sum_{j=1}^{N}\omega_{jm}k_j,\\
    r_{im}
        &=\operatorname{softmax}_{m}\!\left(
        \gamma(q_iU_q)(c_mU_k)^\top/\tau
        \right),
    \end{aligned}
    \label{eq:read_assignment}
\end{equation}
where $U_q,U_k\in\mathbb{R}^{d\times d}$ are learned projections
and the softmax is taken over banks.
Unlike the learned write prototypes, these addresses depend on
the current image.
Their construction ties bank selection to the patch assignments
that formed the associative states.
Accordingly, the retrieved representation is:
\begin{equation}
    u_i
    =\phi_{\widetilde\theta}(q_i)
    \left(\sum_{m=1}^{M}r_{im}\widetilde W_{3,m}\right).
    \label{eq:memory_retrieval}
\end{equation}
Each query accesses a mixture of associative states through
the same adapted feature map.
Substituting~Eq.~\eqref{eq:fast_updates} into
Eq.~\eqref{eq:memory_retrieval} makes the role of writing and
reading explicit:
\begin{equation}
    \begin{aligned}
    u_i
        &={}\phi_{\widetilde\theta}(q_i)W_3+\gamma\sum_{j=1}^{N}\beta_{ij}
        \left[
        \phi_{\widetilde\theta}(q_i)\phi_{\theta}(k_j)^\top
        \right]v_j,\\
    \beta_{ij}
        &=\sum_{m=1}^{M}r_{im}\omega_{jm},
    \end{aligned}
    \label{eq:association_interpretation}
\end{equation}
where the coefficient $\beta_{ij}$ combines the write assignment of
patch $j$ with the read assignment of query $i$, while the
feature inner product determines the association's signed response.
Note that this expansion is interpretive, retrieval uses bank states without a query-patch matrix.

To adaptively integrate the retrieved representation
with the slow memory, we introduce a query-dependent gate
$g_i=2\sigma(q_iw_g+b_g)$ and compute
$y_i=s_i+g_i(u_i-s_i)$, where $\sigma$ is the sigmoid function,
$s_i=f_{\Theta}(q_i)$ is the slow-memory output, and
$w_g\in\mathbb{R}^{d\times1}$ and $b_g\in\mathbb{R}$
are per-head gate parameters.
The gate allows attenuation or amplification of the adaptation
increment.

\subsection{Teacher-Guided Memory Learning}
\label{sec:integration_training}

\noindent\textbf{Model conversion.}
We replace global softmax attention with factorized fast memory
while preserving the pretrained projections, normalization layers,
residual connections, and feed-forward blocks.
Following T$^5$~\cite{li2026linearizing}, we normalize
patch keys across spatial positions independently per channel,
then apply residual depthwise convolutions to the queries and
normalized keys on the two-dimensional patch grid.
The projected values remain unchanged.
For classification queries, we bypass spatial mixing and
allow direct access to the same patch memory.

\noindent\textbf{Prediction supervision.}
We fine-tune all student parameters with a frozen softmax Transformer teacher, combining classification and logit distillation losses:
\begin{equation}
    \begin{aligned}
    \mathcal{L}_{\mathrm{out}}
        &=(1-\alpha)\mathcal{L}_{\mathrm{CE}}
        (z^{\mathrm{S}},t)
        +\alpha\mathcal{L}_{\mathrm{KD}},\\
    \mathcal{L}_{\mathrm{KD}}
        &=T^2D_{\mathrm{KL}}\!\left(
        p^{\mathrm{T}}\,\Vert\,p^{\mathrm{S}}
        \right),
    \end{aligned}
    \label{eq:output_distillation}
\end{equation}
where $\mathcal{L}_{\mathrm{CE}}$ is cross-entropy,
$D_{\mathrm{KL}}$ is the Kullback-Leibler divergence,
and $z^{\mathrm{S}}$ and $t$ are student logits and classification targets.
The teacher and student distributions $p^{\mathrm{T}}$ and
$p^{\mathrm{S}}$ use softmax with temperature $T$;
$\alpha$ balances the two loss terms.

\noindent\textbf{Retrieval supervision.}
To complement prediction-level distillation, we guide how queries access individual memory banks.
Specifically, we map teacher attention into the student's
memory space using the write assignments.

Formally, for corresponding layers and heads, let
$A^{\mathrm{teacher}}\in\mathbb{R}^{N\times N}$
denote teacher attention on the aligned patch grid, normalized
over patch keys.
Let $P=[p_{jm}]\in\mathbb{R}^{N\times M}$ and
$R=[r_{im}]\in\mathbb{R}^{N\times M}$ denote the student's
write assignments and patch-query read probabilities.
The bank-level supervision is defined as:
\begin{equation}
    \begin{aligned}
    \widehat R
        &=A^{\mathrm{teacher}}\operatorname{sg}(P),\\
    \mathcal{L}_{\mathrm{read}}
        &=\mathbb{E}_{\ell,h,i}\!\left[
        D_{\mathrm{KL}}\!\left(
        \widehat R^{\ell,h}_{i,:}
        \,\Vert\,R^{\ell,h}_{i,:}
        \right)\right],
    \end{aligned}
    \label{eq:read_distillation}
\end{equation}
where $\operatorname{sg}$ denotes stop-gradient.
The expectation averages over layers $\ell$, heads $h$,
patch queries $i$, and training images.
Since each row of $P$ sums to one, $\widehat R_{i,:}$
defines the distribution of teacher attention across banks.
We use the write assignments $P$ rather than the
bank-normalized weights $\omega$.
Here, stop-gradient fixes the targets while allowing
gradients through the predicted read distributions.

\noindent\textbf{Joint objective.}
The training objective combines prediction-level
distillation with memory access:
\begin{equation}
    \mathcal{L}
    =\mathcal{L}_{\mathrm{out}}
    +\lambda_{\mathrm{read}}\mathcal{L}_{\mathrm{read}},
    \label{eq:overall_objective}
\end{equation}
where $\lambda_{\mathrm{read}}=0.03$, and teacher computation
and both distillation losses are confined to training.

\subsection{Hardware-Efficient Implementation}
\label{sec:hardware_efficient}

\noindent\textbf{IO-Efficient Execution.}
The factorized design allows slow key features $\phi_\theta(K)$
and adapted query features $\phi_{\widetilde\theta}(Q)$ to be
computed once and shared across banks.
Our IO-aware implementation fuses feature projections with
nonlinear transformations and reuses shared operands.
Writing directly accumulates compact associative states,
while retrieval aggregates bank responses on the fly,
avoiding $NMd$ weighted-value and $N_qMd$ bank-response
intermediates.

\noindent\textbf{Memory-Efficient Training.}
During training, selected activations are recomputed in
the backward pass to reduce memory usage.
Gradients flow through memory adaptation and routing
without approximations.
Per head, forward computation requires
$\mathcal{O}((N+N_q)Md^2)$ operations and
$\mathcal{O}((N+N_q)(d+M)+Md^2)$ storage.
Both scale linearly with token count for fixed $M$ and $d$,
while banks increase associative capacity
without duplicating feature adaptation.

\section{Experiments}
\label{sec:exp}
 
We evaluate FFM on image classification, class-conditional and text-to-image image generation.
Sec.~\ref{sec:exp-setup} describes the protocol and the per-task settings,
Sec.~\ref{sec:exp-main} reports the main results, training throughput and memory,
and Sec.~\ref{sec:exp-ablation} analyzes the design of FFM through controlled ablations.
 
\subsection{Experimental Setup}
\label{sec:exp-setup}
 
\noindent\textbf{Linearization protocol.}
We follow the protocol of $T^5$~\cite{li2026linearizing}.
The softmax attention of a pretrained Transformer is replaced by a linear-complexity token mixer, every other parameter is inherited from the teacher, and the converted model is fine-tuned with the teacher's training recipe.
We substitute FFM for the TTT mixer of $T^5$ under comparable experimental settings, focusing the comparison on the token mixer.
None of our models uses neighborhood attention~\cite{hassani2023neighborhood} or any other local softmax window~\cite{liu2021swin}.
\begin{figure*}[t]
\centering
\includegraphics[width=0.9\linewidth]{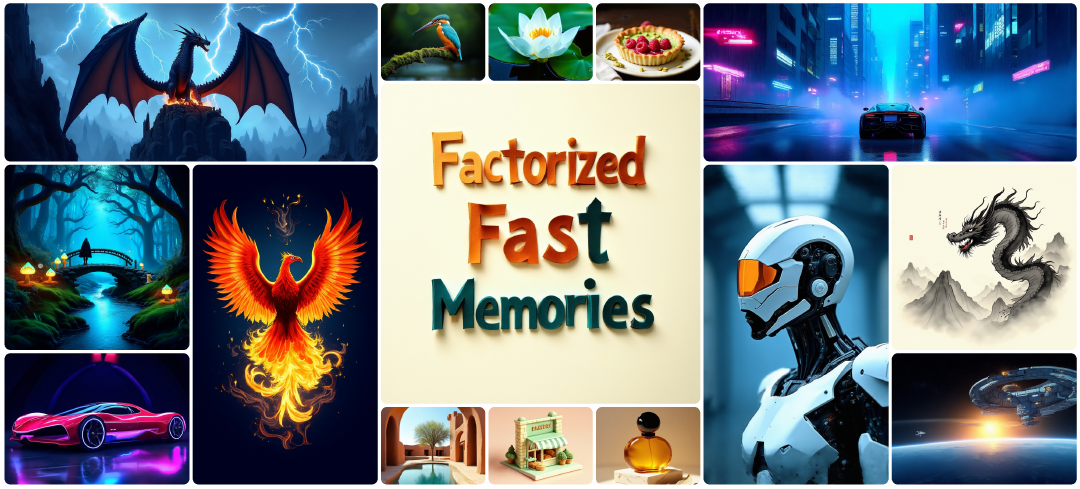}
\vspace{-4mm}
\caption{Samples generated at various resolutions by SD3.5 Medium~\cite{esser2024scaling} linearized with FFM.}
\label{fig:t2ivis}
\vspace{-2mm}
\end{figure*}

\noindent\textbf{Baseline methods.}
We compare against the two linearizing methods of~\cite{li2026linearizing}.
$T^5$ replaces softmax attention with a single TTT memory and is softmax-free.
$T^{5+}$ additionally keeps local softmax attention~\cite{hassani2023neighborhood}.
Because it reintroduces softmax computation, we list it as a reference rather than as a direct competitor of softmax-free models.
 
\noindent\textbf{Image classification.}
We convert DeiT-T, DeiT-S, and DeiT-B~\cite{touvron2021deit} with $M{=}8$ banks and fine-tune each model on ImageNet-1K~\cite{deng2009imagenet} for 30 epochs at $224^2$ with AdamW and a batch size of 2048.
For DeiT-T, we use the average-pooled checkpoint from~\cite{li2026linearizing} for distillation, while DeiT-S and DeiT-B use the official \texttt{[CLS]}-token checkpoints.
We train all models using the joint objective in Eq.~\eqref{eq:overall_objective}.
 
\noindent\textbf{Image generation.}
Both generative models use $M{=}4$ banks.
For class-conditional generation, we convert DiT-XL/2~\cite{peebles2023scalable} at $256^2$ and fine-tune it for 8 epochs, $0.57\%$ of the 1400 epochs used to train the teacher.
We report FID, sFID, and Inception Score (IS) on 50K samples generated using the DDPM sampler with 250 sampling steps and a classifier-free guidance (CFG) scale of 1.5.
For text-to-image generation, we convert Stable Diffusion 3.5 Medium~\cite{esser2024scaling} (SD3.5M), fine-tune it on the aesthetic dataset of~\cite{zou2026advancing}, and report GenEval~\cite{ghosh2023geneval} and DPG-Bench~\cite{hu2024ella}.
 
\subsection{Main Results}
\label{sec:exp-main}
 
\begin{table}[t]
\centering
\setlength{\abovecaptionskip}{0.05cm}
\caption{\textbf{Comparison of linearized DeiT models} on ImageNet-1K~\cite{deng2009imagenet} (Top-1, \%).
All converted models inherit the teacher's weights and are fine-tuned for 30 epochs.
Results for $T^{5}$ and $T^{5+}$ are taken from~\cite{li2026linearizing}; ``--'': not reported.
$^\ddagger$\,Retains local softmax attention, listed for reference.
\textbf{Bold}: best softmax-free model.}
\label{tab:imagenet-main}
\small
\setlength{\tabcolsep}{5.8pt}
\renewcommand{\arraystretch}{0.95}
\begin{tabular}{lcccc}
\toprule
Method & Softmax-free & DeiT-T & DeiT-S & DeiT-B \\
\midrule
\textcolor{black!50}{DeiT (teacher)} & \textcolor{black!50}{\xmark} & \textcolor{black!50}{72.05} & \textcolor{black!50}{79.90} & \textcolor{black!50}{81.80} \\
$T^{5+\ddagger}$~\cite{li2026linearizing} & \xmark & 72.06 & 79.64 & -- \\
$T^{5}$~\cite{li2026linearizing} & \cmark & 71.19 & 79.00 & -- \\
\rowcolor{ours}
FFM (Ours) & \cmark & \textbf{72.19} & \textbf{79.41} & \textbf{81.32} \\
\bottomrule
\end{tabular}
\vspace{-4mm}
\end{table}

\noindent\textbf{Results on image classification.}
Table~\ref{tab:imagenet-main} reports the conversion of DeiT at three scales.
FFM exceeds the teacher by $0.14$ points on DeiT-T and stays within half a point of it on DeiT-S ($-0.49$) and DeiT-B ($-0.48$).
Compared with the softmax-free $T^5$, FFM gains $1.00$ points on DeiT-T and $0.41$ points on DeiT-S.
$T^{5+}$, which keeps local softmax attention, is $0.13$ points below FFM on DeiT-T and $0.23$ points above it on DeiT-S.
\cite{li2026linearizing} reports no DeiT-B result; FFM reaches $81.32\%$ at this scale.
 
\begin{table}[t]
\centering
\small
\setlength{\abovecaptionskip}{0.05cm}
\caption{\textbf{Comparison of class-conditional image generation} on ImageNet $256^2$.
For linearized models, Epochs denotes fine-tuning after inheriting pretrained DiT-XL/2 weights; FT-Ratio is relative to the teacher's 1400 training epochs.
$^\dagger$\,Two-stage training: 14 blocks initialized with 8K samples (200 epochs each, $\approx17.5$ ImageNet-equivalent epochs) + fine-tuning on 10\% for 50K steps ($\approx10$ epochs).
$^\ddagger$\,Retains local softmax attention.}
\label{tab:class_conditional_imagenet}
\setlength{\tabcolsep}{3.0pt}
\renewcommand{\arraystretch}{0.9}
\begin{tabular}{lccccc}
\toprule
Model & Epochs & FT-Ratio & FID$\downarrow$ & sFID$\downarrow$ & IS$\uparrow$ \\
\midrule
DiM-L~\cite{teng2024dim} & -- & -- & 2.64 & -- & -- \\
DiM-H~\cite{teng2024dim} & -- & -- & 2.40 & -- & -- \\
DiffuSSM-XL-G~\cite{yan2024diffusssm} & -- & -- & 2.28 & -- & 259.1 \\
\midrule
ADM~\cite{dhariwal2021diffusion} & -- & -- & 10.94 & 6.02 & 101.0 \\
CDM~\cite{ho2022cascaded} & -- & -- & 4.88 & -- & 158.7 \\
RIN~\cite{jabri2023scalable} & -- & -- & 3.42 & -- & 182.0 \\
LDM-4-G~\cite{rombach2022high} & -- & -- & 3.60 & -- & 247.7 \\
\midrule
SimpleDiff~\cite{hoogeboom2023simple} & -- & -- & 2.77 & -- & 211.8 \\
MaskGIT~\cite{chang2022maskgit} & -- & -- & 6.18 & -- & 182.1 \\
SiT-XL~\cite{ma2024sit} & 1400 & -- & 2.06 & -- & 277.5 \\
DiT-XL/2~\cite{peebles2023scalable} & 1400 & -- & 2.27 & 4.60 & 278.2 \\
\midrule
LiT-XL/2~\cite{wang2025lit} & 280 & 20\% & 2.32 & -- & 265.2 \\
Hyena-X~\cite{chandrasegaran2025grafting} & $\sim28^{\dagger}$ & 2\% & 2.74 & -- & 273.3 \\
Hyena-Y~\cite{chandrasegaran2025grafting} & $\sim28^{\dagger}$ & 2\% & 2.72 & -- & 273.4 \\
\midrule
$T^{5}$~\cite{li2026linearizing} & 8 & 0.57\% & 3.21 & 5.56 & 221.6 \\
$T^{5+\ddagger}$~\cite{li2026linearizing} & 8 & 0.57\% & 2.48 & 4.84 & 267.9 \\
\rowcolor{ours}
FFM (Ours) & 8 & 0.57\% & 2.40 & 4.78 & 272.4 \\
\bottomrule
\end{tabular}
\vspace{-6mm}
\end{table}

\noindent\textbf{Results on class-conditional generation.}
Table~\ref{tab:class_conditional_imagenet} applies the same linearization to DiT-XL/2.
$T^5$, $T^{5+}$, and FFM are all fine-tuned for 8 epochs with the same recipe, which is the smallest fine-tuning budget in the table (about 28 epochs for Hyena~\cite{chandrasegaran2025grafting} and 280 for LiT~\cite{wang2025lit}).
FFM reaches an FID of 2.40, an sFID of 4.78, and an IS of 272.4, 0.13 from the softmax teacher.
Among softmax-free linearizing, FFM improves over $T^5$ by 0.81 FID.

\noindent\textbf{Results on text-to-image generation.}
Table~\ref{tab:t2i-main} reports SD3.5 results.
Every model except the zero-shot one is fine-tuned on the same data~\cite{zou2026advancing}, so the comparison separates the effect of the data from that of the token mixer.
Fine-tuning the softmax model on this data raises GenEval from $0.66$ to $0.72$ and DPG-Bench from $83.57$ to $84.03$.
$T^{5+}$ keeps the GenEval score of $0.72$ and adds $0.23$ points on DPG-Bench.
FFM reaches $0.74$ on GenEval and $84.61$ on DPG-Bench, and is the only conversion that exceeds the fine-tuned softmax model on both benchmarks.
Figure~\ref{fig:t2ivis} shows samples from the linearized model at several resolutions, covering fantasy scenes, photorealistic objects, and stylized text.

\begin{table}[t]
\centering
\setlength{\abovecaptionskip}{0.05cm}
\caption{\textbf{Comparison of text-to-image generation models} using SD3.5 Medium.
ZS: zero-shot teacher. FT: teacher fine-tuned on the aesthetic composition dataset~\cite{zou2026advancing}, which is also used to fine-tune both linearized models.}
\label{tab:t2i-main}
\small
\setlength{\tabcolsep}{1.2pt}
\begin{tabular}{lcccc}
\toprule
Metric & SD3.5M (ZS) & SD3.5M (FT) & $T^{5+}$~\cite{li2026linearizing} & FFM (Ours) \\
\midrule
GenEval$\uparrow$ & \textcolor{black!50}{0.66} & \textcolor{black!50}{0.72} & 0.72 & \cellcolor{ours}\textbf{0.74} \\
DPG-Bench$\uparrow$ & \textcolor{black!50}{83.57} & \textcolor{black!50}{84.03} & 84.26 & \cellcolor{ours}\textbf{84.61} \\
\bottomrule
\end{tabular}
\vspace{-4mm}
\end{table}

\begin{table}[t]
\centering
\setlength{\abovecaptionskip}{0.05cm}
\caption{\textbf{Ablation of the number of banks} on DeiT (Top-1, \%).
$\Delta$ denotes the gain of $M{=}8$ over $M{=}1$.}
\label{tab:imagenet-capacity}
\small
\setlength{\tabcolsep}{6.3pt}
\begin{tabular}{@{}lcccccc@{}}
\toprule
Backbone & $1$ & $2$ & $4$ & $6$ & $8$ & $\Delta$ \\
\midrule
DeiT-T & 71.25 & 71.44 & 72.09 & 72.16 & \cellcolor{ours}\textbf{72.19} & $+0.94$ \\
DeiT-S & 79.10 & 79.14 & 79.29 & 79.37 & \cellcolor{ours}\textbf{79.41} & $+0.31$ \\
DeiT-B & 81.16 & 81.20 & 81.26 & 81.28 & \cellcolor{ours}\textbf{81.32} & $+0.16$ \\
\bottomrule
\end{tabular}
\vspace{-4mm}
\end{table}

\begin{figure*}[t]
\centering
\includegraphics[width=0.95\linewidth]{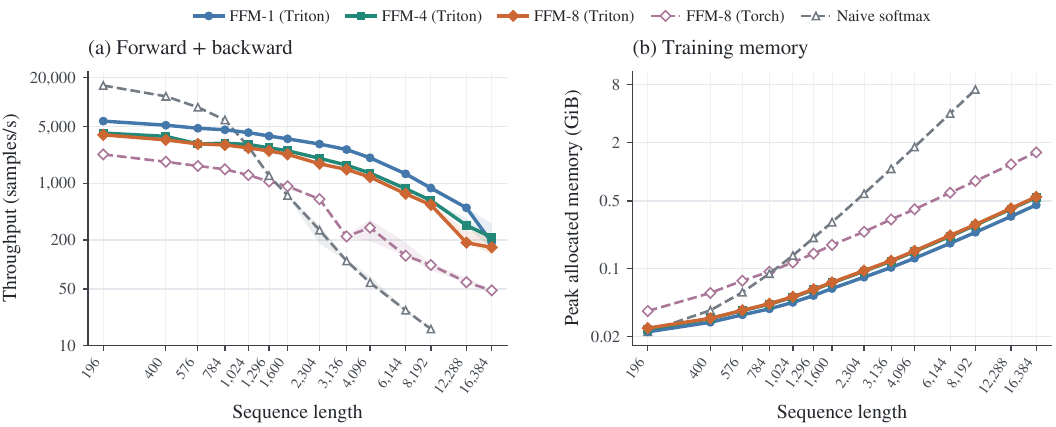}
\vspace{-3mm}
\caption{\textbf{Training throughput (left) and peak memory (right)} as a function of sequence length.
We compare naive softmax attention with FFM ($M{\in}\{1,4,8\}$) in a PyTorch implementation and a fused Triton kernel.
Measured on NVIDIA L40 GPU with batch size 16, and FP16 mixed precision.
The softmax curve ends at 8192 tokens, because longer sequences run out of memory.}
\label{fig:efficiency}
\vspace{-4mm}
\end{figure*}

\noindent\textbf{Efficiency.}
Figure~\ref{fig:efficiency} reports throughput and peak memory versus sequence length.
At short lengths, naive softmax attention is fastest, reaching 16K samples/s at 196 tokens versus 4-6K for FFM.
With linear complexity in sequence length for fixed bank count and head dimension, Triton overtakes softmax at approximately 1K-1.3K tokens, depending on bank count; the gap widens.
At 8192 tokens, softmax attention uses about 7.1\,GiB, while FFM with $M{=}8$ uses about 0.29\,GiB.
Increasing the number of banks from $M{=}1$ to $M{=}8$ increases peak memory by 9-21\%, while cutting throughput by 17-63\%.
At 4096 tokens and above, the Triton implementation with $M{=}8$ achieves 3.1-5.8$\times$ the throughput of its PyTorch counterpart while using one-third as much memory.

\subsection{Ablation Studies}
\label{sec:exp-ablation}
 
By default, ablations convert DeiT-T and DeiT-S with $M{=}8$ banks for classification in Sec.~\ref{sec:exp-setup}.
Three differently seeded DeiT-T runs yield $72.19\,{\pm}\,0.01$ Top-1 and $91.22\,{\pm}\,0.03$ Top-5.
Therefore, we treat Top-1 differences of $0.03$ points or less as run-to-run variation, and we apply the same threshold to DeiT-S.

\noindent\textbf{Ablation of bank count.}
Table~\ref{tab:imagenet-capacity} varies $M$ from 1 to 8.
Accuracy rises monotonically at every scale, and the gain from factorization shrinks as the backbone grows: $+0.94$ points on DeiT-T, $+0.31$ on DeiT-S, and $+0.16$ on DeiT-B.
Most of the gain is reached by $M{=}4$; going from 4 to 8 banks adds $0.10$, $0.12$, and $0.06$ points.

\noindent\textbf{Ablation of feature sharing.}
FFM shares a feature update across banks and keeps the association memory bank-specific, so its state is $(M{+}2)d^2$ instead of $3Md^2$ for independent banks.
Table~\ref{tab:imagenet-sharing} compares the two on DeiT-S.
At equal bank count, the independent variant is ahead by $0.03$ points at every $M$, within run-to-run variation, while holding up to $2.4\times$ the state ($24d^2$ vs.\ $10d^2$ at $M{=}8$).
At equal state, sharing is better by $0.12$ points at $6d^2$ and by $0.10$ points at $12d^2$.
A fixed state budget is better spent on more association banks than on copies of the feature update.

\begin{table}[t]
\centering
\setlength{\abovecaptionskip}{0.05cm}
\caption{\textbf{Ablation of feature-update sharing} on DeiT-S (Top-1, \%).
State counts the maintained matrices in units of $d^2$.}
\label{tab:imagenet-sharing}
\small
\setlength{\tabcolsep}{6.8pt}
\renewcommand{\arraystretch}{0.9}
\begin{tabular}{lcccccc}
\toprule
& \multicolumn{3}{c}{Independent} & \multicolumn{3}{c}{Shared} \\
\cmidrule(lr){2-4}\cmidrule(l){5-7}
Setting & $M$ & State & Top-1 & $M$ & State & Top-1 \\
\midrule
\multirow{3}{*}{\shortstack[l]{\emph{Equal bank}\\\emph{count}}}
& 2 & $6d^2$  & 79.17 & 2 & $4d^2$  & 79.14 \\
& 4 & $12d^2$ & 79.32 & 4 & $6d^2$  & 79.29 \\
& 8 & $24d^2$ & 79.44 & 8 & $10d^2$ & 79.41 \\
\midrule
\multirow{2}{*}{\emph{Equal state}}
& 2 & $6d^2$  & 79.17 & \cellcolor{ours}4  & \cellcolor{ours}$6d^2$  & \cellcolor{ours}\textbf{79.29} \\
& 4 & $12d^2$ & 79.32 & \cellcolor{ours}10 & \cellcolor{ours}$12d^2$ & \cellcolor{ours}\textbf{79.42} \\
\bottomrule
\end{tabular}
\vspace{-6mm}
\end{table}

\noindent\textbf{Ablation of components.}
Table~\ref{tab:imagenet-components} ablates model components.
\emph{(i) Memory construction and updates.}
Removing the association update reduces Top-1 by $0.90$ points on DeiT-T and $0.54$ on DeiT-S, the largest drop.
Removing the shared feature update reduces Top-1 by $0.15$ and $0.08$ points, respectively.
Fixed spatial writing instead of content-based assignment reduces Top-1 by $0.17$ and $0.12$ points.
Learned addresses have a smaller effect: static addresses of matched size reduce Top-1 by at most $0.04$ points, and static prototypes by at most $0.09$.
\emph{(ii) Gating and local mixing.}
A constant gate ($g{=}2$) reduces Top-1 by $0.06$ points on DeiT-T, with an effect within run-to-run variation on DeiT-S. Removing the gate ($g{=}1$) reduces Top-1 by $0.10$ and $0.14$ points, respectively.
Removing depthwise convolution on queries and keys reduces Top-1 by $0.87$ and $0.42$ points, respectively, the second-largest drop.

\begin{table}[t]
\centering
\setlength{\abovecaptionskip}{0.05cm}
\caption{\textbf{Ablation of model components} at $M{=}8$ (Top-1, \%).
Each row changes one component of the full model.
Gray: within run-to-run variation (${\le}\,0.03$).}
\label{tab:imagenet-components}
\small
\setlength{\tabcolsep}{3.0pt}
\begin{tabular}{llcc}
\toprule
Component & Variant & DeiT-T & DeiT-S \\
\midrule

\rowcolor{ours}
 & FFM (full) & \textbf{72.19} & \textbf{79.41} \\

\midrule
\multirow{2}{*}{\emph{Update paths}}
 & w/o feature update & 72.04 \dneg{0.15} & 79.33 \dneg{0.08} \\
 & w/o association update & 71.29 \dneg{0.90} & 78.87 \dneg{0.54} \\

\midrule
\multirow{3}{*}{\shortstack[l]{\emph{Writing and}\\\emph{addressing}}}
 & Fixed spatial writing & 72.02 \dneg{0.17} & 79.29 \dneg{0.12} \\
 & Static addresses & 72.17 \dnoise{0.02} & 79.37 \dneg{0.04} \\
 & Static prototypes & 72.10 \dneg{0.09} & 79.38 \dnoise{0.03} \\

\midrule
\multirow{3}{*}{\shortstack[l]{\emph{Gating and}\\\emph{local mixing}}}
 & Constant gate ($g{=}2$) & 72.13 \dneg{0.06} & 79.38 \dnoise{0.03} \\
 & No gate ($g{=}1$) & 72.09 \dneg{0.10} & 79.27 \dneg{0.14} \\
 & w/o Q/K dwconv & 71.32 \dneg{0.87} & 78.99 \dneg{0.42} \\

\bottomrule
\end{tabular}
\vspace{-2mm}
\end{table}

\noindent\textbf{Ablation of objectives.}
Table~\ref{tab:imagenet-read_kd} evaluates the contribution
of training objective. 
Logit distillation improves Top-1 accuracy by $0.10$ points at $M{=}1$ and $0.13$ points at $M{=}8$.
With eight banks, bank-level read distillation provides a further $0.06$-point gain, yielding $79.41\%$ accuracy.

\begin{table}[t]
\centering
\setlength{\abovecaptionskip}{0.05cm}
\caption{\textbf{Ablation of training objectives} on DeiT-S
(Top-1, \%).
$\mathcal{L}_{\mathrm{CE}}$: cross-entropy.
$\mathcal{L}_{\mathrm{KD}}$: logit distillation.
$\mathcal{L}_{\mathrm{read}}$: bank-level read distillation.}
\label{tab:imagenet-read_kd}
\small
\setlength{\tabcolsep}{14.5pt}
\renewcommand{\arraystretch}{0.95}
\begin{tabular}{@{}ccccc}
\toprule
Banks & $\mathcal{L}_{\mathrm{CE}}$
          & $\mathcal{L}_{\mathrm{KD}}$
          & $\mathcal{L}_{\mathrm{read}}$ & Top-1 \\
\midrule
\multirow{2}{*}{$M=1$}
  & \cmark & \xmark & \xmark & 79.00 \\
  & \cmark & \cmark & \xmark & 79.10 \\
\midrule
\multirow{3}{*}{$M=8$}
  & \cmark & \xmark & \xmark & 79.22 \\
  & \cmark & \cmark & \xmark & 79.35 \\
  & \cellcolor{ours}\cmark
  & \cellcolor{ours}\cmark
  & \cellcolor{ours}\cmark
  & \cellcolor{ours}\textbf{79.41} \\
\bottomrule
\end{tabular}
\vspace{-2mm}
\end{table}

\begin{table}[t]
\centering
\setlength{\abovecaptionskip}{0.05cm}
\caption{\textbf{Ablation of resolution} on DeiT-S (Top-1, \%).
$\Delta$ denotes the gain of $M{=}8$ over $M{=}1$.}
\label{tab:imagenet-resolution}
\small
\setlength{\tabcolsep}{13pt}
\renewcommand{\arraystretch}{0.9}
\begin{tabular}{@{}ccccc@{}}
\toprule
Resolution & Tokens & $M{=}1$ & $M{=}8$ & $\Delta$ \\
\midrule
$224^2$ & 196 & 79.10 & \cellcolor{ours}\textbf{79.41} & $+0.31$ \\
$448^2$ & 784 & 80.29 & \cellcolor{ours}\textbf{80.55} & $+0.26$ \\
\bottomrule
\end{tabular}
\vspace{-4mm}
\end{table}
 
\noindent\textbf{Ablation of resolution.}
FFM summarizes context in a fixed-size state, so longer sequences require compression into the same number of banks.
To test whether factorization helps in this regime, Table~\ref{tab:imagenet-resolution} fine-tunes DeiT-S at $448^2$, raising token count from 196 to 784.
Both benefit at higher resolution, and FFM retains its advantage over the single-bank mixer, with the margin decreasing by $0.05$ points.

\begin{figure}[t]
\centering
\includegraphics[width=\linewidth]{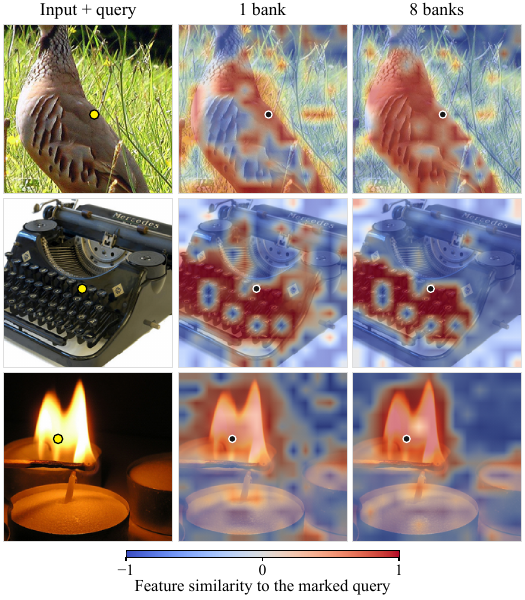}
\vspace{-6mm}
\caption{\textbf{Memory-update features} of DeiT-S with $M{=}1$ and $M{=}8$ for the queried region.
The 8-bank model responds coherently over the queried region, while the single-bank model fragments at object boundaries and activates unrelated regions.}
\label{fig:feature_similarity}
\vspace{-5mm}
\end{figure}

\noindent\textbf{Memory visualization.}
Figure~\ref{fig:feature_similarity} compares the memory-update features of DeiT-S with one bank and with eight banks.
With eight banks, the response is coherent over the queried region and activation on unrelated regions is reduced.
The single-bank response fragments at object boundaries.
This is consistent with a single matrix having to store several unrelated associations, although the visualization alone does not establish this mechanism.
 
\section{Conclusion}
\label{sec:conclusion}

We present Factorized Fast Memories for linearizing pretrained Vision Transformers into TTT layers.
We show a single fast memory superimposes all patch associations, while replicating fast learners repeats feature adaptation per copy.
Our method factorizes a fast learner into one image-adaptive feature map shared within each head and multiple bank-specific associative states, so each additional bank costs only an associative
matrix and memory computation stays linear in token count.
Learned write assignments couple bank updates, content-based reads, and bank-level relational distillation.
Experiments on image classification, class-conditional image generation, and text-to-image generation demonstrate its effectiveness.
In future work, we plan to choose the bank count adaptively and extend to higher-resolution and video generation.

\end{document}